\documentclass{article}
\let\reportaddcontentsline\addcontentsline
\PassOptionsToPackage{sort}{natbib} \usepackage[preprint]{colm2026_conference}
\let\addcontentsline\reportaddcontentsline
\setcitestyle{numbers,square,citesep={,}}
\usepackage{placeins}

\usepackage[utf8]{inputenc}
\usepackage[T1]{fontenc}
\usepackage[english]{babel}
\usepackage{amsmath,amssymb}
\usepackage{graphicx}
\usepackage{booktabs,multirow,makecell}
\usepackage{array,longtable}
\usepackage{rotating,pdflscape}
\usepackage{subcaption}
\usepackage{enumitem}
\usepackage[titletoc]{appendix}
\usepackage{CJKutf8}
\usepackage{microtype}
\usepackage{url}
\usepackage{xcolor}
\definecolor{cvblue}{rgb}{0.15, 0.45, 0.68}
\definecolor{cred}{HTML}{A10035}
\usepackage{hyperref}
\hypersetup{colorlinks=true, citecolor=cvblue, urlcolor=cred, linkcolor=cred, anchorcolor=cred}
\usepackage{report_frontmatter}
\usepackage{setspace}
\usepackage{fdsymbol}
\usepackage{changepage}
\usepackage{wrapfig}

\usepackage{xcolor}
\usepackage{listings}
\usepackage{tcolorbox}
\tcbuselibrary{listings,skins,breakable}

\definecolor{codebg}{HTML}{F7F8FA}
\definecolor{codeborder}{HTML}{D8DEE8}
\definecolor{codetitle}{HTML}{EAF0F7}
\definecolor{codeblue}{HTML}{315A86}
\definecolor{codegreen}{HTML}{42735B}
\definecolor{codeerror}{HTML}{925252}

\lstdefinelanguage{RobotJSON}{
    morestring=[b]",
    morekeywords={true,false,null},
    sensitive=true
}

\lstdefinestyle{robotbase}{
    basicstyle=\ttfamily\footnotesize,
    keywordstyle=\color{codeblue}\bfseries,
    stringstyle=\color{codegreen},
    commentstyle=\color{black!50},
    columns=fullflexible,
    keepspaces=true,
    showstringspaces=false,
    showspaces=false,
    showtabs=false,
    breaklines=true,
    numbers=none,
    tabsize=2,
    aboveskip=0pt,
    belowskip=0pt
}

\newtcblisting{robotcode}[2][]{
    enhanced,
    breakable,
    listing only,
    listing engine=listings,
    colback=codebg,
    colframe=codeborder,
    colbacktitle=codetitle,
    coltitle=codeblue,
    fonttitle=\small\bfseries,
    title={#2},
    boxrule=0.5pt,
    arc=2mm,
    left=3mm,
    right=3mm,
    top=2mm,
    bottom=2mm,
    before skip=10pt,
    after skip=10pt,
    listing options={
        style=robotbase,
        language=RobotJSON
    },
    #1
}

\tcbset{
    robotresponse/.style={
        colbacktitle=green!7!white,
        coltitle=codegreen
    },
    roboterror/.style={
        colbacktitle=red!5!white,
        coltitle=codeerror
    },
    robottext/.style={
        listing options={
            style=robotbase,
            language={}
        }
    }
}

\makeatletter
\renewcommand{\subsubsection}{%
  \@startsection{subsubsection}{3}{\z@}%
    {-1.5ex plus -0.5ex minus -.2ex}%
    {0.5ex plus .2ex}%
    {\normalsize\bfseries\upshape\raggedright}}
\makeatother

\usepackage{colortbl,needspace,float,xurl}
\definecolor{tableGroup}{HTML}{F1F2F4}
\definecolor{tableOurs}{HTML}{F0EBF7}
\definecolor{tableAccent}{HTML}{6D5795}
\definecolor{paperInk}{HTML}{282A30}
\definecolor{paperMuted}{HTML}{D4D2D0}
\definecolor{paperTeal}{HTML}{BF4B22}
\definecolor{molinxblue}{HTML}{0073C7}

\newcommand{\modelname}{Neso-Flash}

\usepackage{CJKutf8}

\newlength{\reporticonheight}
\newcommand{\reporttitleicon}{%
  \settoheight{\reporticonheight}{N}%
  \raisebox{-.39\reporticonheight}{%
    \includegraphics[height=2.14\reporticonheight]{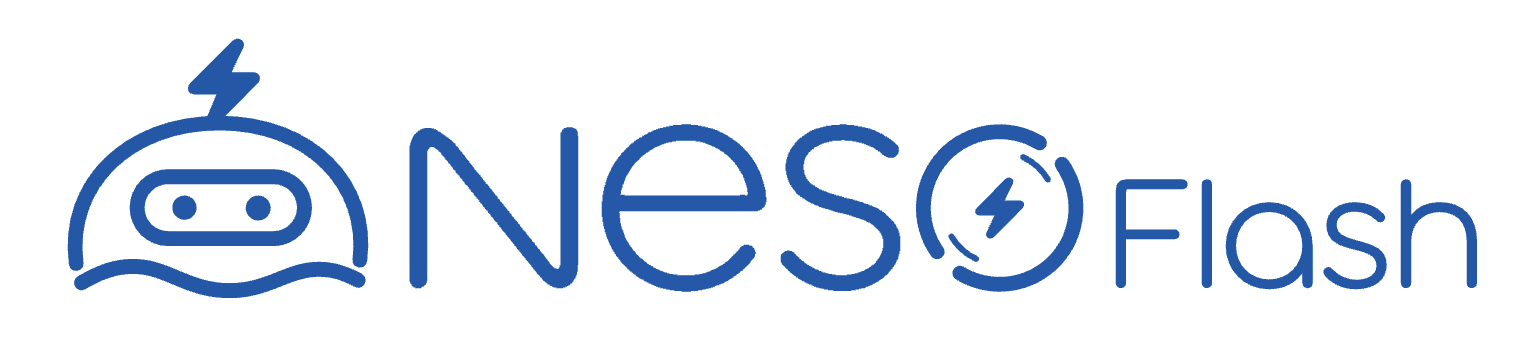}}%
  \kern-.09em}

\title{\texorpdfstring{\reporttitleicon}{Neso-Flash}: Decoupling Thinking and Acting\\for Fast Robot-Use Agents}
\author{MolinX Team}
\reportdate{\today} 
\reporthomepage{https://molinx.com/research/neso-flash/}
\reportgithub{https://github.com/molinx-ai/Neso}
\reporthuggingface{https://huggingface.co/collections/molinx-ai/neso}
\begin{document}
\onehalfspacing
\pagenumbering{arabic}
\reporttitlepage

\begin{abstract}
Robot-Use Agents (RUAs) extend the agentic capabilities of large language models (LLMs) to robot manipulation, demonstrating promising generalization across objects, scenes, and robot embodiments. Existing RUAs generally follow an observe--think--act loop in which they perform detailed reasoning about visual feedback at the cost of substantial inference latency. To achieve fast action execution while preserving deliberate planning, we introduce \textbf{\modelname}, a unified robot-use agent that integrates a \textbf{\emph{Thinker-Actor}} paradigm into a single multimodal policy. \modelname{} plans the task as a main \textbf{Thinker} agent that spawns an \textbf{Actor} subagent for one subtask at a time. Inheriting the Thinker's multimodal context and reasoning trace, the Actor executes closed-loop actions in non-thinking mode using fresh visual feedback and reports back with the latest observation for further planning. 
We train \modelname{} from Neso-27B~\citep{li2026neso} via end-to-end hierarchical reinforcement learning, which combines hierarchical progress-based credit assignment with shared-prefix tree training across forked trajectories. On LIBERO, \modelname{} achieves $4.17\times$ higher action throughput than Neso-27B while generating $79.1\%$ fewer tokens per action, yielding a $2.18\times$ wall-clock speedup on successful episodes (excluding simulation overhead). Besides, \modelname{} improves success rates across LIBERO-Goal and Levels 2 and 3 of LIBERO-Enhance while matching Neso-27B overall in zero-shot transfer to dual-arm tasks on RoboDojo.
\end{abstract}

\FloatBarrier
\begin{figure}[ht]
    \centering
    \includegraphics[width=\linewidth]{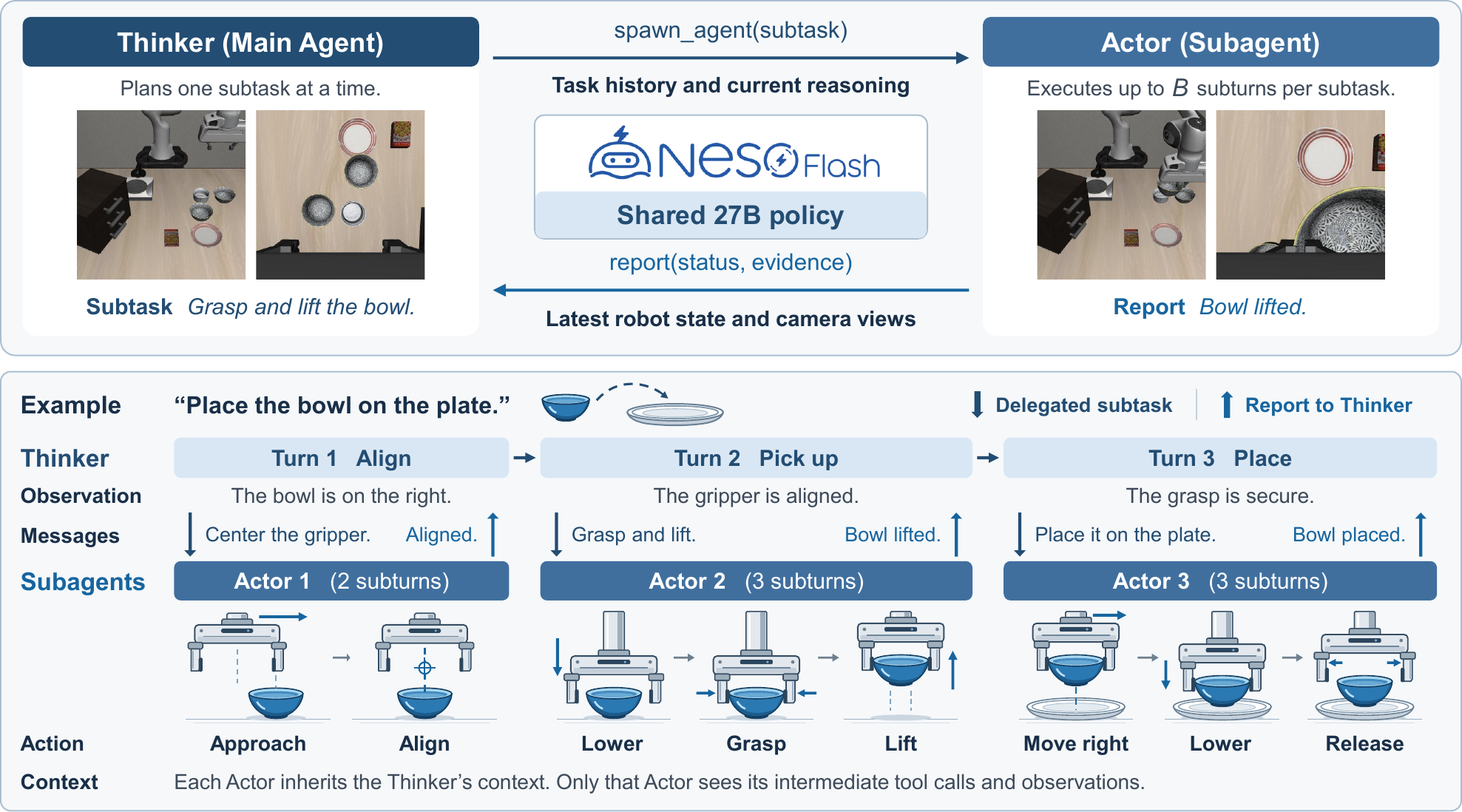}
    \caption{\textbf{Overview of \modelname.} A single policy with shared parameters $\theta$ alternates between high-level planning (Thinker) and low-level execution (Actor). 
    }
    \label{fig:method_overview}
\end{figure}

\reportbodylayout
\raggedbottom


\section{Introduction}
\label{sec:introduction}

Just as a Computer-Use Agent (CUA) operates a computer through screenshots and mouse clicks~\citep{anthropic2024computeruse,openai2025cua}, a Robot-Use Agent (RUA) controls a robot through visual observations and action commands~\citep{pear,unirobotagent,ora2026v01}. Through this interface, large language models (LLMs) can use their knowledge of objects and spatial relationships to decide how to carry out a physical task. Given an instruction, the model can break it down into subgoals, use camera images and robot state to monitor progress, and revise its plan when an action fails~\citep{li2026neso,zhang2026eta0}. Recent studies show that RUAs can perform novel tasks~\citep{pear,zhang2026eta0}, manipulate in new scene layouts~\citep{liu2026phycoder,si2026pyruacoder,guo2026fastrua,hu2026roma}, and even transfer their skills to unseen robot embodiments~\citep{li2026neso,zhang2026eta0,li2026aurorua}.

\begin{figure}[t]
    \centering
    \includegraphics[width=\linewidth]{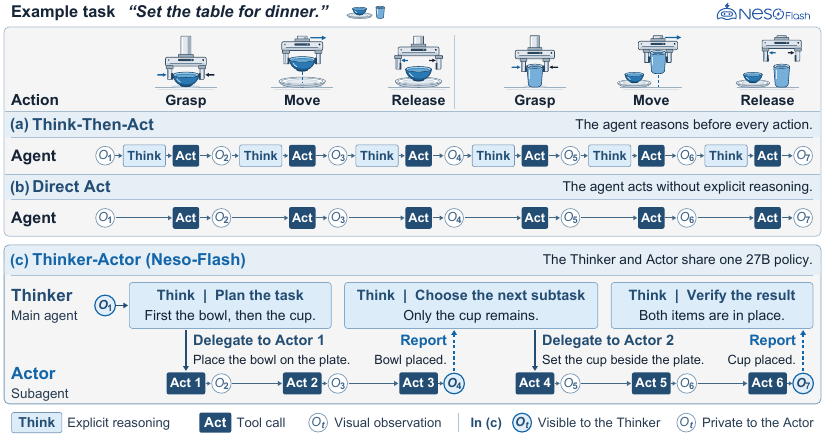}
    \caption{
    \textbf{When do robot-use agents reason?} All three approaches use the latest visual observation $O_t$ to select each action. \textbf{(a) Think-Then-Act} generates a reasoning trace before every action. \textbf{(b) Direct Act} issues tool calls without explicit reasoning. \textbf{(c) Thinker-Actor (\modelname).} The Thinker plans and delegates one subtask at a time. The Actor follows the plan over multiple steps with thinking disabled. The Thinker uses the Actor's report and the latest observation to revise the plan or confirm completion.}
    \label{fig:intro_delegation}
\end{figure}

Despite these advances, the inference latency of RUAs remains a major obstacle to efficient robot manipulation. In the \emph{Think-Then-Act} paradigm shown in Figure~\ref{fig:intro_delegation}(a), the agent generates an explicit reasoning trace before every action, often leaving the robot waiting several seconds for its next command~\citep{pear}.
To alleviate the latency caused by reasoning, FlashRobo~\citep{yang2026flashrobo} optimizes the decoding speed during thinking, but it still reasons before every action. An alternative is \emph{Direct Act}, shown in Figure~\ref{fig:intro_delegation}(b), where the agent generates actions from observations without explicit reasoning. Fast-RUA~\citep{guo2026fastrua} and PyRUA-Coder~\citep{si2026pyruacoder} propose to disable extended reasoning and rely on specialized perception tools to accelerate robot execution, however, this may limit their adaptability to unfamiliar settings. 
These trade-offs arise because existing methods apply a uniform reasoning strategy across an episode, even though different stages of manipulation place distinct demands on reasoning.
Decomposing a long-horizon task, resolving spatial constraints, and recovering from failures require deliberate reasoning, whereas executing a well-specified subtask such as approaching, aligning, or grasping primarily relies on immediate visual feedback. Once a clear subtask plan and task context are established, individual low-level actions no longer require lengthy reasoning traces. This motivates letting the model generate its own subtask guidance in thinking mode and then carry out the resulting multi-step execution with thinking disabled, allowing a single planning step to guide multiple low-level actions.

Building on this insight and prior hierarchical robot policies~\citep{shi2025hirobot,physicalintelligence2025pi05}, we introduce \textbf{\modelname}, a unified robot-use agent built on a \emph{Thinker-Actor} architecture that decouples deliberate reasoning from fast action execution within a single multimodal model. As illustrated in Figure~\ref{fig:intro_delegation}(c), a single multimodal model alternates between two complementary roles. The \textbf{Thinker} reasons about the task, plans the next subtask, and delegates it to an \textbf{Actor} subagent. The Actor inherits the Thinker's multimodal context and reasoning trace, then executes multiple actions in non-thinking mode using fresh visual feedback at each step. It returns an execution report and the latest observation so the Thinker can assess progress and revise its plan. We develop \modelname{} from Neso~\citep{li2026neso} by jointly training Thinker planning and Actor execution through reinforcement learning with hierarchical credit assignment based on task progress~\citep{procredit,li2026neso}. Compared with dual-system approaches that delegate execution to separate low-level VLA policies~\citep{shi2025hirobot,physicalintelligence2025pi05}, keeping task decomposition and execution within the same multimodal LLM yields stronger steerability across a broader range of subtasks.

On LIBERO~\citep{libero} with $B=16$, \modelname{} achieves $4.17\times$ the action throughput of Neso-27B (0.641 vs.\ 0.154~act/s) and generates $79.1\%$ fewer tokens per action (164.86 vs.\ 789.64). On successful episodes, mean wall-clock time excluding simulation falls from 321.9~s to 147.8~s, a $2.18\times$ speedup. Success rates remain comparable on LIBERO-Spatial and improve across all three LIBERO-Goal variants (Origin, Plus~\citep{fei2026liberoplus}, and Pro~\citep{zhou2025liberopro}), with the largest gain on Pro (32.2\% vs.\ 24.4\%, up 7.8 percentage points). On LIBERO-Enhance~\citep{li2026neso}, success rises from 64.0\% to 76.0\% on Level 2 and from 36.0\% to 52.0\% on Level 3. In zero-shot dual-arm transfer on RoboDojo~\citep{robodojo}, \modelname{} improves General Pick-up success from 60.0\% to 75.0\% over Neso-27B.

In summary, our main contributions are as follows:
\begin{itemize}
    \item We propose the \textbf{\emph{Thinker-Actor}} paradigm for robot-use agents, decoupling deliberate task planning from fast, closed-loop execution within a single multimodal policy.
    \item We train \modelname{} from Neso~\citep{li2026neso} with hierarchical reinforcement learning, combining shared multimodal context prefixes across forked Thinker–Actor trajectories with hierarchical credit assignment over planning and execution steps.
    \item We show that \modelname{} executes actions faster on LIBERO while improving generalization to unseen goals and retaining zero-shot transfer to dual-arm tasks.
\end{itemize}

\section{Method}
\label{sec:framework}
\label{sec:thinker_actor}

To improve the efficiency of RUA, we present \modelname{}, a unified robot-use agent built on a Thinker-Actor framework that decouples high-level planning from short-horizon manipulation.
As shown in Figure~\ref{fig:method_overview}, a single multimodal policy \(\pi_\theta\) assumes both roles, alternating between two complementary modes of operation.
In \modelname, the \textbf{Thinker} plans and delegates concrete subtasks in thinking mode, while the \textbf{Actor} carries out multi-step, closed-loop execution directly from visual feedback, allowing a single planning step to guide multiple robot actions. Below, we formalize this two-level decision-making and context-transfer process (Section~\ref{sec:ta_framework}), introduce our hierarchical reinforcement learning recipe (Section~\ref{sec:training_recipe}), and describe how shared multimodal prefixes are reused across both inference and training (Section~\ref{sec:ta_optimization}).

\subsection{Thinker-Actor Decision-Making}
\label{sec:ta_framework}
Given a natural language instruction, \modelname{} organizes robot interactions into two levels of decision-making. We refer to each high-level decision made by the Thinker as a \emph{turn} and each low-level decision made by the Actor within a delegation as a \emph{subturn}. A single Thinker turn can thus encompass multiple Actor subturns. The two roles share the same policy parameters \(\theta\) but differ in their tool permissions and reasoning modes. We denote the shared policy in its Thinker and Actor modes by \(\pi_\theta^{\mathrm{T}}\) and \(\pi_\theta^{\mathrm{A}}\), respectively.


\smallskip
\noindent \textbf{Thinker.}
At turn $t$, the Thinker maintains an interaction history $h_t$ comprising the task instruction, previous decisions, multimodal observations, and execution reports from previous Actors.
It performs explicit reasoning to assess task progress and formulate a plan.
When delegating, the Thinker selects a short-horizon subtask $g_t$ for the Actor to execute.
We model this decision as $ g_t \sim \pi_\theta^{\mathrm{T}}(\cdot \mid h_t) $.

\smallskip
\noindent \textbf{Actor.}
Given a delegated subtask $g_t$, the Actor interacts with the environment through a sequence of subturns.
At subturn $k$, its local context $c_{t,k}$ includes the inherited history, the subtask instruction, and the Actor's previous tool calls and corresponding environmental feedback.
The Actor can request observations, manipulate the robot, or report the outcome.
It directly samples a tool call $a_{t,k}$ without explicit reasoning according to $ a_{t,k} \sim \pi_\theta^{\mathrm{A}}(\cdot \mid c_{t,k}) $.
Upon termination, the Actor returns an execution report to the Thinker, summarizing the actions taken, key observations, and the subtask outcome.

\begin{figure}[t]
    \centering
    \includegraphics[width=\linewidth]{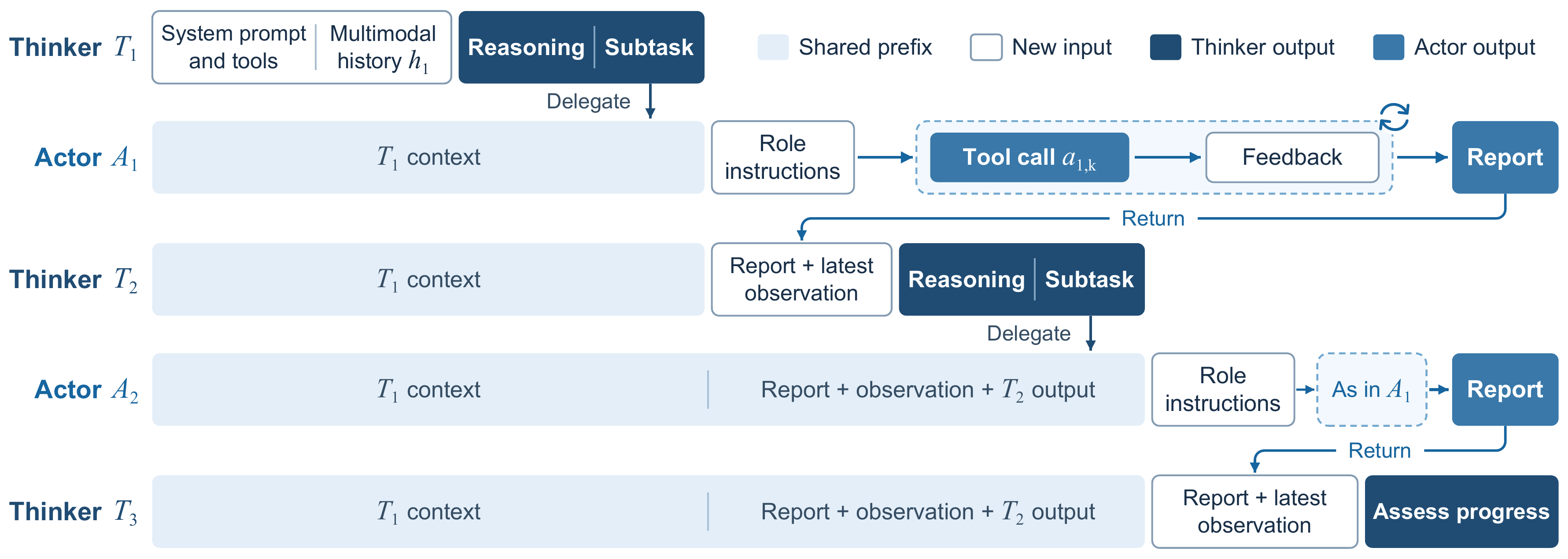}
    \caption{\textbf{Thinker--Actor collaboration across two delegations.} The shared prefix (light blue) grows across Thinker turns. Upon delegation, the Actor inherits the Thinker's context and appends its role instructions. It executes a sequence of tool calls with environmental feedback. Only the execution report and latest observation are appended to the Thinker's context for the next turn.}
    \label{fig:thinker-actor-context}
\end{figure}

\smallskip
\noindent \textbf{Context Sharing and Information Flow.}
At each delegation, the Actor inherits the Thinker's interaction history $h_t$, reasoning trace, and subtask instruction $g_t$ as its initial context $c_{t,1}$.
Figure~\ref{fig:thinker-actor-context} shows how the two roles extend this context.
After the Thinker delegates at $T_1$, the Actor appends tool calls and feedback to its local context on branch $A_1$, using each observation to choose its next action.
At $T_2$, the Thinker uses the Actor's report, the latest robot state, and camera observations to update its plan and delegate the next subtask to $A_2$.
Intermediate tool calls and feedback remain on $A_1$, keeping the Thinker's history compact.

\subsection{Hierarchical Reinforcement Learning}
\label{sec:training_recipe}
Within a single delegation, the Actor may grasp an object, lose its grip, and grasp it again.
The Thinker should receive credit for the net progress achieved throughout the delegation, while the Actor requires finer-grained feedback on individual decisions.
We therefore extend the process supervision in Neso~\cite{li2026neso} to both levels of the decision hierarchy.

\smallskip
\noindent \textbf{Hierarchical Reward Assignment.}
For trajectory $i$, let $\Phi_{i,m} \in [0,1]$ denote the task progress measured by the simulator after the $m$-th robot motion, with $\Phi_{i,0}$ denoting the initial progress.
Following \cite{procredit}, we define the reward associated with each motion as:
\begin{equation}
    \delta_{i,m} = \lambda (\Phi_{i,m} - \Phi_{i,m-1}),
\end{equation}
where $\lambda$ controls the contribution of task progress.

For each role $r \in \{\mathrm{T},\mathrm{A}\}$, let $d$ index its decisions in chronological order throughout the trajectory.
For the Thinker, $d$ coincides with the turn index $t$.
For the Actor, $d$ counts subturns across all delegations.
Let $\mathcal{M}_{i,d}^{r}$ denote the set of robot motion indices attributable to decision $d$ of role $r$.
The immediate reward for this decision is:
\begin{equation}
    u_{i,d}^{r} = \sum_{m \in \mathcal{M}_{i,d}^{r}} \delta_{i,m}.
\end{equation}
For a Thinker delegation, this set covers all motions executed during the delegation.
For an Actor subturn, it covers only the motions executed through that tool call.
Decisions with no associated robot motions, such as observation queries, receive zero immediate reward.

To account for the long-term consequences of each decision, we compute the long-term return for each decision by accumulating rewards for the same role from the current decision onward and adding the terminal task success indicator \(S_i\in\{0,1\}\):
\begin{equation}\label{eq:ta-decision-return}
    G_{i,d}^{r} = S_i + \sum_{j=d}^{D_i^{r}} u_{i,j}^{r},
\end{equation}
where $D_i^{r}$ denotes the total number of decisions made by role $r$ in trajectory $i$.
Both roles accumulate rewards until the trajectory ends, starting from the current turn for the Thinker and the current subturn for the Actor. Credit thus extends across delegations. For example, a later Actor’s successful placement contributes to the returns of both the Thinker’s decision to delegate a grasp and the earlier Actor’s execution of it.

To reflect the division of responsibilities between planning and execution, we assign distinct tool permissions to the two roles.
Both roles can query the current robot state and obtain visual observations.
Only the Thinker can initialize the robot, query environment information, and delegate subtasks.
Only the Actor can manipulate the robot and submit execution reports.

A tool call is considered invalid if it violates role-specific permissions or execution preconditions, is malformed, or fails to conform to the argument schema.
Although an invalid tool call yields zero immediate reward, the corresponding decision may still receive a positive return under Eq.~\eqref{eq:ta-decision-return} due to subsequent progress or eventual task success.
For both roles, we therefore replace the return of each invalid decision with a fixed negative value $G_{\mathrm{inv}} < 0$, yielding the adjusted return
\begin{equation}
    \widetilde{G}_{i,d}^{r} =
    \begin{cases}
        G_{\mathrm{inv}}, & \text{if the tool call is invalid}, \\
        G_{i,d}^{r}, & \text{otherwise}.
    \end{cases}
\end{equation}
Applying this penalty after reward accumulation and before advantage estimation ensures that the returns of preceding decisions remain unchanged.

\smallskip
\noindent \textbf{Role-Specific Advantage Estimation.}
The Thinker and the Actor share the same task objective but differ in decision granularity and return distributions.
We therefore combine a shared trajectory-level advantage with a role-specific decision-level advantage.

We sample a group $\mathcal{G}$ of trajectories with the same task instruction and initial environment state.
We combine task success with the net change in progress to obtain the trajectory-level reward:
\begin{equation}
    R_i = S_i + \sum_{m=1}^{M_i}\delta_{i,m}
    = S_i + \lambda(\Phi_{i,M_i}-\Phi_{i,0}),
\end{equation}
where $M_i$ denotes the total number of robot motions in trajectory $i$.
Following group-relative normalization~\cite{deepseekmath}, we compute the advantage of decision $d$ made by role $r$ as:
\begin{equation}
    A_{i,d}^{r} =
    \underbrace{\frac{R_i-\mu_R}{\sigma_R+\epsilon\vphantom{\max(\sigma_r,\sigma_{\min})}}}_{\text{Trajectory-level advantage}}
    +
    \underbrace{\frac{\widetilde{G}_{i,d}^{r}-\mu_r}{\max(\sigma_r,\sigma_{\min})}}_{\text{Role-specific advantage}}.
\end{equation}
Here, $\mu_R$ and $\sigma_R$ denote the mean and sample standard deviation of trajectory rewards $R_i$ within $\mathcal{G}$.
For each role $r$, we compute the corresponding statistics $\mu_r$ and $\sigma_r$ over all adjusted returns $\widetilde{G}_{i,d}^{r}$ for that role within the group.
A small constant $\epsilon$ ensures numerical stability, while the lower bound $\sigma_{\min}$ prevents excessive amplification of small return differences.
Each trajectory is weighted equally when computing trajectory-level statistics, and each decision is weighted equally within its role regardless of response length.

\smallskip
\noindent \textbf{Joint Policy Optimization.}
We jointly optimize the shared policy parameters $\theta$ using the decision-level advantages of both roles.
Each advantage $A_{i,d}^{r}$ is assigned to the tokens sampled by the policy for the corresponding decision.
We exclude environmental feedback and inherited context from the loss.
Let $\mathcal{Y}_{i,d}^{r}$ denote the set of training token positions associated with decision $d$ of role $r$.
The joint objective for a group is:
\begin{equation}
    \mathcal{L}(\theta)=
    \frac{1}{|\mathcal{G}|}
    \sum_{i\in\mathcal{G}}
    \frac{1}{N_i}
    \sum_{r\in\{\mathrm{T},\mathrm{A}\}}
    \sum_{d=1}^{D_i^r}
    A_{i,d}^{r}
    \sum_{n\in\mathcal{Y}_{i,d}^{r}}
    \ell_{i,n}(\theta),
\end{equation}
where $N_i=\sum_r\sum_{d=1}^{D_i^r}|\mathcal{Y}_{i,d}^{r}|$ denotes the total number of policy-generated tokens contributing to the loss in trajectory $i$, and $\ell_{i,n}(\theta)$ denotes the token-level REINFORCE loss before advantage weighting.
We additionally employ truncated importance sampling (TIS)~\cite{yao2025tis} and score centering~\cite{marek2026scorecentering} to mitigate the distribution mismatch between the rollout and training policies under asynchronous training.


\begin{figure}[t]
    \centering
    \includegraphics[width=\linewidth]{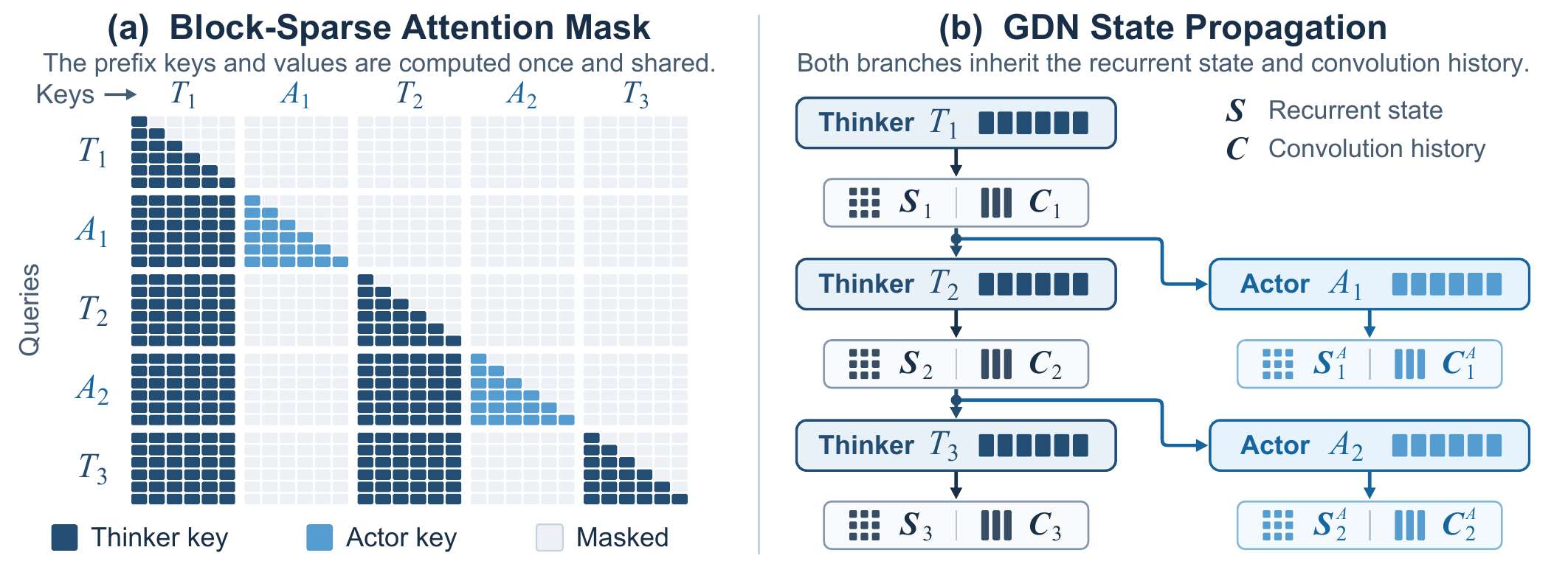}
    \caption{\textbf{Prefix reuse for the two delegations in Figure~\ref{fig:thinker-actor-context}.}
    \textbf{(a) Block-sparse attention mask.} Rows and columns follow the order of token generation. Each token attends to the shared prefix and its own branch up to the current position. The Actor's report and latest observations enter the Thinker's context as new inputs.
    \textbf{(b) GDN state propagation.} At each fork, both branches inherit the shared prefix's recurrent state $S_j$ and local convolution history $C_j$, then update them independently.}
    \label{fig:prefix-reuse}
\end{figure}

\subsection{Efficient Prefix Reuse}
\label{sec:ta_optimization}
In a conventional RUA, a single agent extends its interaction history across turns.
In \modelname{}, each delegation creates a separate Actor branch that shares a multimodal prefix with the Thinker's next turn (Figure~\ref{fig:thinker-actor-context}).
Processing the two branches independently would duplicate computation over this prefix.
We compute it once and reuse it during both inference and training.

\smallskip
\noindent \textbf{Shared Multimodal Prefix.}
At each delegation, the Actor inherits the Thinker's interaction history \(h_t\), current reasoning trace, and subtask instruction \(g_t\). These constitute a common multimodal prefix from which the two roles subsequently extend their respective contexts. To preserve prefix consistency, we use a common system prompt and tool specification, appending the Actor's role-specific instructions only after delegation. We further retain the original token IDs and multimodal input layout of the inherited history. Since both roles share the same policy parameters and operate under causal dependencies, their computations over this common prefix are identical and can therefore be reused.

\smallskip
\noindent \textbf{Prefix Computation Reuse.}
Neso-Flash inherits the hybrid architecture of Qwen3.8-27B, in which prefix reuse involves two types of layers, full attention layers and Gated DeltaNet (GDN) layers. Their distinct mechanisms for encoding historical context require different prefix reuse strategies.
As shown in Figure~\ref{fig:prefix-reuse}(a), we compute the shared prefix keys and values once per full attention layer and reuse them across both continuations. Each subsequent token attends to the shared prefix and its own branch up to the current position. When processing multiple branches jointly, we employ a block-sparse attention mask to preserve causal dependencies and prevent information leakage across branches.
For GDN layers, we partition the Thinker's sequence at delegation boundaries and propagate recurrent states along the computation tree in Figure~\ref{fig:prefix-reuse}(b). At each boundary, the final recurrent state of the preceding segment initializes both the subsequent Thinker segment and the corresponding Actor branch. We additionally preserve the local convolution history of the shared prefix to maintain the continuity of causal convolution across delegation boundaries. The two branches subsequently update their recurrent states and convolution histories independently, ensuring consistency with independent sequence processing.



\AddToHookNext{file/08_implementation_details.tex/after}{%
\FloatBarrier
\subsection{Thinker-Actor Training Details}
\label{sec:ta_configuration}
The following settings apply to the 27B Thinker-Actor policy update in Section~\ref{sec:ta_optimization}.

\noindent\textbf{Rollouts and curriculum.} A rollout batch contains 64 groups of eight trajectories. We draw $B$ uniformly from $\{4,8,12,16,20,24\}$ once per group and reuse it for retries. Both roles sample during training. For the main evaluation we fix $B=16$ and decode the Actor greedily. We balance sampling across available task nodes. A group qualifies with at least three successes. Each child must qualify on two distinct initial states to unlock its parent. Non-root nodes retire after five qualifying states, and roots remain available.

\noindent\textbf{Control and context.} Observation requests and rejected calls count toward $B$. If the Actor has yet to report at the limit, we request a separate report. The Actor also returns early when it reaches the context reserve in Table~\ref{tab:ta_settings}. Compaction retains system instructions, tool definitions, the original task, and a summary. The action budget and decision records persist across compaction. Routing each episode to one inference engine allows the Actor to reuse the cached prefix.

\noindent\textbf{Decision returns.} We record the parent turn, delegation, local step, and motion counts before and after each call. These identify the motions in Eq.~\eqref{eq:turn_reward} even when a branch spans several sequences. For example, lifting a bowl raises progress from $0.2$ to $0.8$ and placing it in a later delegation raises progress to $1$. With $\lambda=0.5$, the delegations earn $0.3$ and $0.1$. On success, the report after lifting has return $1+0.1=1.1$ despite its zero immediate reward.

\noindent\textbf{Invalid calls.} After computing all returns, the reference implementation sets $\widetilde G^r_{i,d}=-0.5$ for malformed calls, disallowed tools, or invalid arguments and uses $\widetilde G^r_{i,d}=G^r_{i,d}$ otherwise. This changes the role baseline but leaves $R_i$ and earlier raw returns intact. A valid grasp that fails physically keeps its measured progress. A singleton contributes zero after centering.

\noindent\textbf{Sampling correction.}
When the rollout policy lags behind the learner, the Thinker-Actor recipe combines truncated importance weights with \href{https://arxiv.org/abs/2609.20807}{score centering (Marek and Ryabinin, 2026)}. At a fixed position, let $q_v$ and $p_v$ denote the rollout and learner probabilities of token $v$. For the set $F$ of the 128 most likely tokens under $q$, we use probabilities normalized over the full vocabulary. Define
\begin{equation}
w_v=\min\!\left(2,\frac{p_v}{q_v}\right),\quad
\eta=\frac{\max(1-\sum_{v\in F}q_v,10^{-6})}{\max(1-\sum_{v\in F}p_v,10^{-6})},\quad
\alpha=\eta\min(2,1/\eta).
\label{eq:ta_weights}
\end{equation}
For sampled token $a$, we replace the log probability in Eq.~\eqref{eq:ta_loss} by
\begin{equation}
\operatorname{sg}(w_a)\log p_a
-\sum_{v\in F}\operatorname{sg}(q_v w_v-\alpha p_v)\log p_v .
\label{eq:ta_center}
\end{equation}
The first term reweights the sampled token. The second uses the recorded alternatives at the same position, with $\eta$ accounting for probability mass outside $F$.

\begin{table}[!htbp]
\centering\small
\caption{\textbf{Thinker-Actor reference settings.} Execution decisions are counted per delegation. All delegations share the episode action budget.}
\label{tab:ta_settings}
\begin{tabular*}{\linewidth}{@{\extracolsep{\fill}}ll@{}}
\toprule
Setting & Value \\
\midrule
Progress weight $\lambda$ and discounts $(\gamma_T,\gamma_A)$ & $0.5$ and $(1,1)$ \\
Normalization constants $\epsilon$ and $\sigma_{\min}$ & $10^{-6}$ and $0.01$ \\
LIBERO~\cite{libero} action budget & 200 motion or gripper commands \\
Consecutive decisions without motion & 16 across both roles \\
Context window and compaction threshold & 65,536 and 49,152 tokens \\
Actor tool call and report limits & 128 and 4,096 generated tokens \\
Context reserved for returning control & 6,144 tokens \\
\bottomrule
\end{tabular*}
\end{table}
\FloatBarrier
}

\section{Experiments}
\label{sec:experiments}
We evaluate \modelname{} in terms of task success, generalization, and inference efficiency against Neso-27B and representative baselines. Specifically, Section~\ref{sec:exp_setup} outlines the evaluation benchmarks, baselines, and metrics; Section~\ref{sec:exp_main} reports LIBERO results and zero-shot dual-arm transfer on RoboDojo; Section~\ref{sec:exp_efficiency} analyzes inference efficiency relative to Neso-27B alongside a trajectory-level case study; and Section~\ref{sec:case-study} presents real-world demonstrations.

\subsection{Experimental Setup}
\label{sec:exp_setup}
\textbf{Tasks.} We evaluate \modelname{} on LIBERO-Spatial and LIBERO-Goal using the original tasks~\cite{libero} and their Plus~\cite{fei2026liberoplus} and Pro~\cite{zhou2025liberopro} variants. \modelname{} is trained exclusively on LIBERO-Spatial, which serves as our in-domain benchmark. LIBERO-Goal tests out-of-distribution generalization to unseen goals, while Levels 1, 2, and 3 of LIBERO-Enhance further assess generalization to changes in objects, targets, and scenes. We also evaluate zero-shot transfer from single-arm to dual-arm manipulation on the General Pick-up and Stack Bowls subsets of RoboDojo~\cite{robodojo}.

\noindent\textbf{Policies.}
In \modelname{}, the Thinker delegates a subgoal to the Actor, which
can execute multiple actions before reporting back.
Both roles share a single 27B policy.
For LIBERO, we allow up to 200 motion or gripper commands per episode.
In Table~\ref{tab:main-success}, we compare \modelname{} with four groups of
baselines: a proprietary multimodal LLM (GPT-6 Astra~\cite{openai2026gpt6astra}), specialized VLA
and world-action policies ($\pi_{0.5}$~\cite{physicalintelligence2025pi05} and Fast-WAM~\cite{yuan2026fast}), open-weight LLMs
(DeepSeek-V4.1-Flash (1017)~\cite{xu2026deepseek}, Qwen3.5-4B~\cite{qwen35blog}, and Qwen3.8-27B~\cite{qwen38}),
and single-system RUAs (Neso-4B/27B~\cite{li2026neso}).
We also compare \modelname{} with Neso-27B under the same evaluation
protocol to quantify the inference cost of each architecture
(Figure~\ref{fig:libero-efficiency}).

\noindent\textbf{Efficiency metrics.}\quad
We evaluate inference efficiency using four metrics.
For episode \(i\), let \(A_i\) denote the number of executed
motion and gripper commands, \(L_i\) the total number of
generated tokens across all model calls, and
\(T_i^{\mathrm{wait}}\) the cumulative time spent waiting
for model responses.
We compute \emph{action throughput} \(R\) (act/s) and
\emph{output tokens per action} \(C\) (tokens/act)
over all \(N=160\) episodes, including failures,
\[
    R = \frac{\sum_{i=1}^{N} A_i}
             {\sum_{i=1}^{N} T_i^{\mathrm{wait}}},
    \qquad
    C = \frac{\sum_{i=1}^{N} L_i}
             {\sum_{i=1}^{N} A_i}.
\]
For each policy's set of successful episodes \(\mathcal{S}\),
we further report \emph{mean wall-clock time excluding
simulation} (s) and \emph{mean actions per episode}
(acts/episode). To approximate instantaneous execution,
we subtract the time spent on simulated robot motion and
image capture \(T_i^{\mathrm{sim}}\) from the total episode
duration \(T_i^{\mathrm{wall}}\), while preserving the
complete action sequence.
\[
    \overline{T}_{\mathrm{net}}
    = \frac{1}{|\mathcal{S}|}
      \sum_{i\in\mathcal{S}}
      \left(T_i^{\mathrm{wall}}-T_i^{\mathrm{sim}}\right),
    \qquad
    \overline{A}
    = \frac{1}{|\mathcal{S}|}
      \sum_{i\in\mathcal{S}} A_i.
\]
We report throughput gains, wall-clock speedups, and
relative changes in token consumption per action
with respect to Neso-27B.

\subsection{Task Success and Cross-Benchmark Generalization}
\label{sec:exp_main}
Table~\ref{tab:main-success} reports task success across 9 LIBERO variants together with zero-shot dual-arm transfer on RoboDojo. On in-domain LIBERO-Spatial, \modelname{} trails Neso-27B by 2.8 to 4.2 percentage points across Origin, Plus, and Pro. The ranking reverses on out-of-distribution LIBERO-Goal, where \modelname{} exceeds Neso-27B by more than 7 percentage points on each variant. The gains are larger under the stronger object and scene perturbations of LIBERO-Enhance, where \modelname{} reaches 76.0\% success on Level~2 and 52.0\% on Level~3. Averaged across all nine LIBERO variants, success rises from 50.2\% for Neso-27B to 54.3\% for \modelname{}.

Across model families, specialized VLA and world-action policies lead on standard LIBERO-Spatial and LIBERO-Goal splits, while their success rates fall sharply under the scene and layout shifts in LIBERO-Enhance and drop to zero under cross-embodiment transfer. Hierarchical reinforcement learning substantially improves on the Qwen3.8 base model across every suite, whereas a clear gap remains relative to the proprietary GPT-6 Astra baseline.

On zero-shot dual-arm transfer in RoboDojo, \modelname{} reaches 75.0\% success on General Pick-up, exceeding Neso-27B at 60.0\% and outperforming Neso-4B, open-weight LLMs, and zero-shot VLA policies by wide margins. On Stack Bowls, \modelname{} records a 2.3 process score and 0.0\% success, showing that precise bimanual stacking remains challenging under zero-shot cross-embodiment transfer.

\begin{table*}[!tbp]
\centering
\caption{\textbf{Task success on LIBERO and zero-shot dual-arm transfer on RoboDojo.} LIBERO columns report success rates (\%, SR) across in-domain Spatial (\texttt{ID}) and out-of-distribution Goal and Enhance (\texttt{OOD}) variants. RoboDojo columns report zero-shot dual-arm success rate (SR, \%) and process reward (Score, 0 to 100). Baseline results follow Neso, including GPT-6 Astra scores from $^{\diamondsuit}$\citet{pear} and $^{\heartsuit}$\citet{zhou2026largemultimodalmodels}.}
\label{tab:main-results}
\label{tab:main-success}
\label{tab:robodojo-results}
\setlength{\tabcolsep}{0pt}
\renewcommand{\arraystretch}{1.12}
\fontsize{8}{9.5}\selectfont
\def\resultgroup#1{\rowcolor{tableGroup}[0pt][0pt]\multicolumn{14}{@{}l@{}}{\rule{0pt}{2.3ex}\bfseries #1}\\}
\newcommand{\resultsep}{\hspace{1.1pt}\color{black!25}\vrule width 0.6pt\hspace{1.1pt}}
\resizebox{\linewidth}{!}{%
\begin{tabular}{@{}l!{\hspace{3.4pt}\resultsep}
  *{3}{w{c}{19.89pt}}!{\resultsep}
  *{3}{w{c}{19.89pt}}!{\resultsep}
  *{3}{w{c}{19.89pt}}!{\resultsep\hspace{6.4pt}}
  *{2}{w{c}{25.1pt}}!{\hspace{7pt}}*{2}{w{c}{25.1pt}}@{}}
\toprule
& \multicolumn{9}{c!{\resultsep\hspace{6.4pt}}}{\bfseries LIBERO (SR, \%)}
& \multicolumn{4}{c}{\bfseries RoboDojo (\texttt{OOD})\hspace*{7.8pt}} \\
\cmidrule(l{1.7pt}r{10.9pt}){2-10}\cmidrule(l{-4.7pt}r{0pt}){11-14}
& \multicolumn{3}{c!{\resultsep}}{\bfseries Spatial (\texttt{ID})}
& \multicolumn{3}{c!{\resultsep}}{\bfseries Goal (\texttt{OOD})}
& \multicolumn{3}{c!{\resultsep\hspace{6.4pt}}}{\bfseries Enhance (\texttt{OOD})}
& \multicolumn{2}{c!{\hspace{7pt}}}{\makebox[0pt]{\bfseries General Pick-up}}
& \multicolumn{2}{c}{\bfseries Stack Bowls} \\
\cmidrule(l{1.7pt}r{4.5pt}){2-4}\cmidrule(l{1.7pt}r{4.5pt}){5-7}\cmidrule(l{1.7pt}r{10.9pt}){8-10}
\cmidrule(l{-4.7pt}r{1.7pt}){11-12}\cmidrule(l{3.6pt}r{0pt}){13-14}
\bfseries Model & \textbf{Orig.} & \textbf{Plus} & \textbf{Pro} & \textbf{Orig.} & \textbf{Plus} & \textbf{Pro} & \textbf{L1} & \textbf{L2} & \textbf{L3} & \textbf{SR} & \textbf{Score} & \textbf{SR} & \textbf{Score} \\
\midrule
\resultgroup{Proprietary LLMs}
GPT-6 Astra & 82.6\rlap{$^{\diamondsuit}$} & 79.4\rlap{$^{\heartsuit}$} & 93.6 & 80.2\rlap{$^{\diamondsuit}$} & 69.6\rlap{$^{\heartsuit}$} & 79.2 & 80.0 & 92.0 & 84.0 & 84.0 & 84.0 & 62.0 & 66.5 \\
\addlinespace[3pt]
\resultgroup{VLAs / WAMs}
$\pi_{0.5}$ & 98.2 & 89.4 & 68.0 & 97.8 & 77.7 & 53.4 & 28.0 & 32.0 & 4.0 & 0.0 & 0.0 & 0.0 & 0.0 \\
Fast-WAM & 96.6 & 71.3 & 46.7 & 94.7 & 65.3 & 34.2 & 0.0 & 0.0 & 0.0 & 0.0 & 0.0 & 0.0 & 0.0 \\
\addlinespace[3pt]
\resultgroup{Open-weight LLMs}
DeepSeek-V4.1-Flash & 6.0 & 10.1 & 6.0 & 22.0 & 14.5 & 10.0 & 48.0 & 48.0 & 12.0 & 30.0 & 30.0 & 0.0 & 3.0 \\
Qwen3.5-4B & 0.0 & 0.0 & 0.0 & 0.0 & 0.0 & 0.0 & 0.0 & 0.0 & 0.0 & 0.0 & 0.0 & 0.0 & 0.0 \\
Qwen3.8-27B & 0.2 & 1.0 & 0.2 & 3.0 & 4.2 & 3.0 & 12.0 & 12.0 & 0.0 & 26.7 & 26.7 & 0.0 & 1.1 \\
\addlinespace[3pt]
\resultgroup{Single-System RUAs}
Neso-4B & 71.6 & 63.6 & 59.2 & 26.6 & 23.0 & 20.8 & 60.0 & 68.0 & 20.0 & 8.7 & 8.8 & 0.0 & 0.0 \\
Neso-27B & 70.6 & 67.8 & 68.2 & 30.4 & 26.5 & 24.4 & 64.0 & 64.0 & 36.0 & 60.0 & 60.8 & 4.0 & 5.7 \\
\addlinespace[3pt]
\resultgroup{Ours}
\textbf{\modelname} & 67.8 & 63.6 & 65.4 & 37.8 & 34.1 & 32.2 & 60.0 & 76.0 & 52.0 & 75.0 & 75.0 & 0.0 & 2.3 \\
\bottomrule
\end{tabular}%
}
\end{table*}

\subsection{Inference Efficiency}
\label{sec:exp_efficiency}

\begin{figure}[t]
    \centering
    \includegraphics[width=\linewidth]{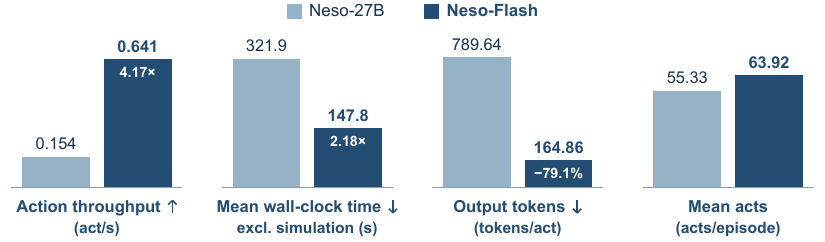}
    
    \caption{\textbf{Inference efficiency on LIBERO.}
We compute action throughput and output tokens per action
over all 160 episodes, including failures.
For each policy, we average wall-clock time (excluding simulation)
and the number of actions over its successful episodes.
We report speedups and the reduction in tokens per action
for Neso-Flash relative to Neso-27B.}
\label{fig:libero-efficiency}
\end{figure}

\begin{figure}[t]
    \centering
    \includegraphics[width=\linewidth]{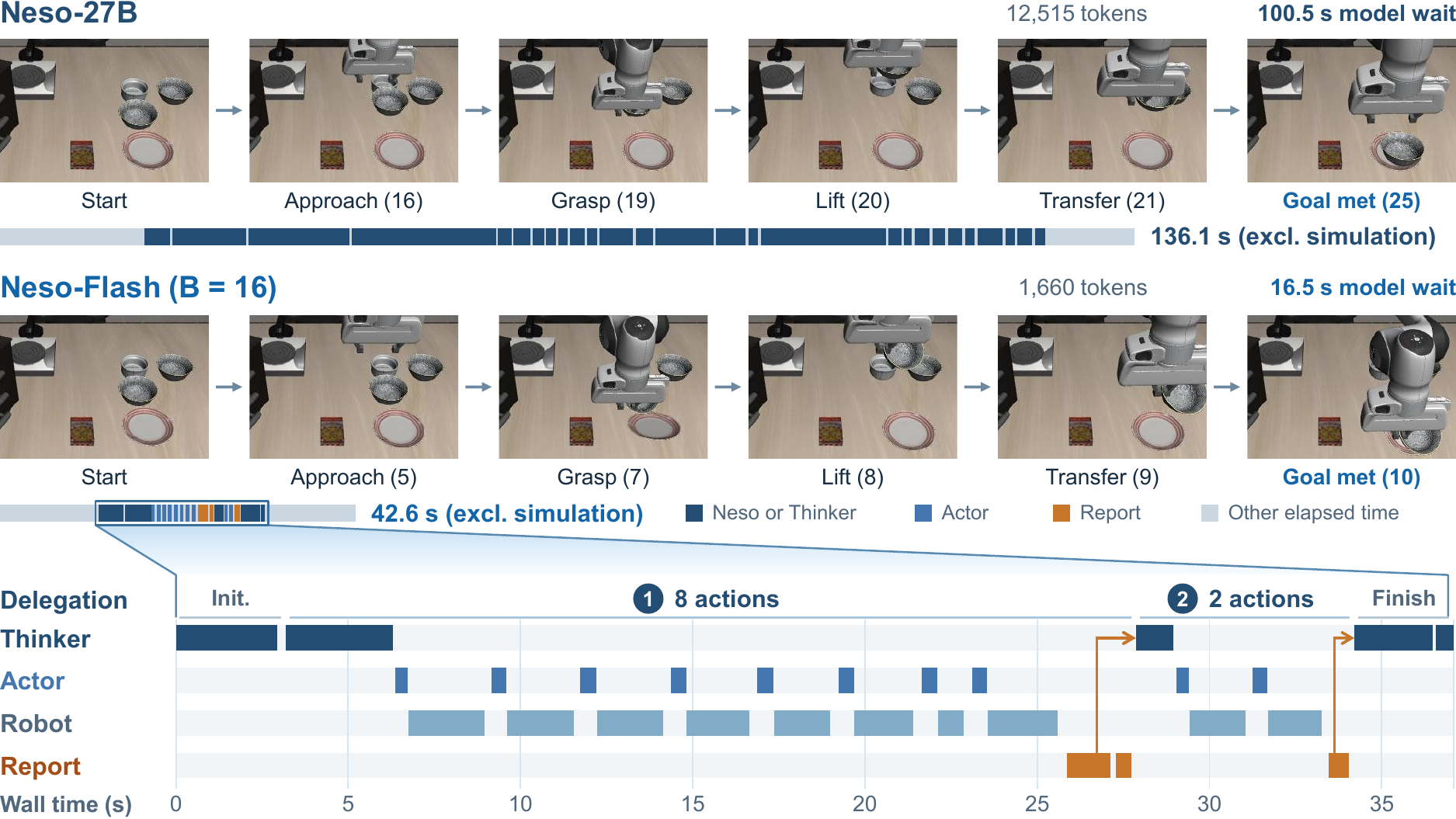}
    \caption{\textbf{Execution trajectories of
    Neso-27B and Neso-Flash on LIBERO.}
    Both policies start from the same initial state.
    Numbers in parentheses indicate action indices.
    The expanded timeline shows how the Thinker
    delegates two subtasks to the Actor, which executes
    eight and two actions, respectively. The expanded
    timeline includes robot execution, while the
    overview bars exclude simulation.}
    \label{fig:libero-case}
\end{figure}

As shown in Figure~\ref{fig:libero-efficiency}, \modelname{}
achieves $4.17\times$ the action throughput of Neso-27B
(0.641 vs.\ 0.154~act/s) across all 160 LIBERO episodes.
A single6Thinker plan can guide multiple Actor actions,
allowing the Actor to respond to fresh visual observations
without generating a reasoning trace at every step.
On average, \modelname{} generates 164.86 tokens per action,
79.1\% fewer than Neso-27B (789.64).
When averaged over each policy's own successful episodes,
\modelname{} takes more actions per episode than Neso-27B
(63.92 vs.\ 55.33), yet reduces mean wall-clock time
excluding simulation from 321.9~s to 147.8~s,
a $2.18\times$ speedup. 
Figure~\ref{fig:libero-case} compares trajectories from the same LIBERO initial state. Neso-27B reasons explicitly before each action, generating 12,515 tokens over 25 actions. Waiting for model responses accounts for 100.5~s of the 136.1~s of wall-clock time excluding simulation. In \modelname{}, the Thinker delegates twice. The Actor first approaches, grasps, and lifts the bowl in eight actions, then returns a brief report and the latest observation. On the second delegation, the Actor transfers and places the bowl in two actions. Total output falls to 1,660 tokens across 10 actions, reducing model waiting time to 16.5~s and yielding a $3.19\times$ speedup in wall-clock time excluding simulation.

\subsection{Case Study}
\label{sec:case-study}

\begin{figure}[t]
    \centering
    \includegraphics[width=\linewidth]{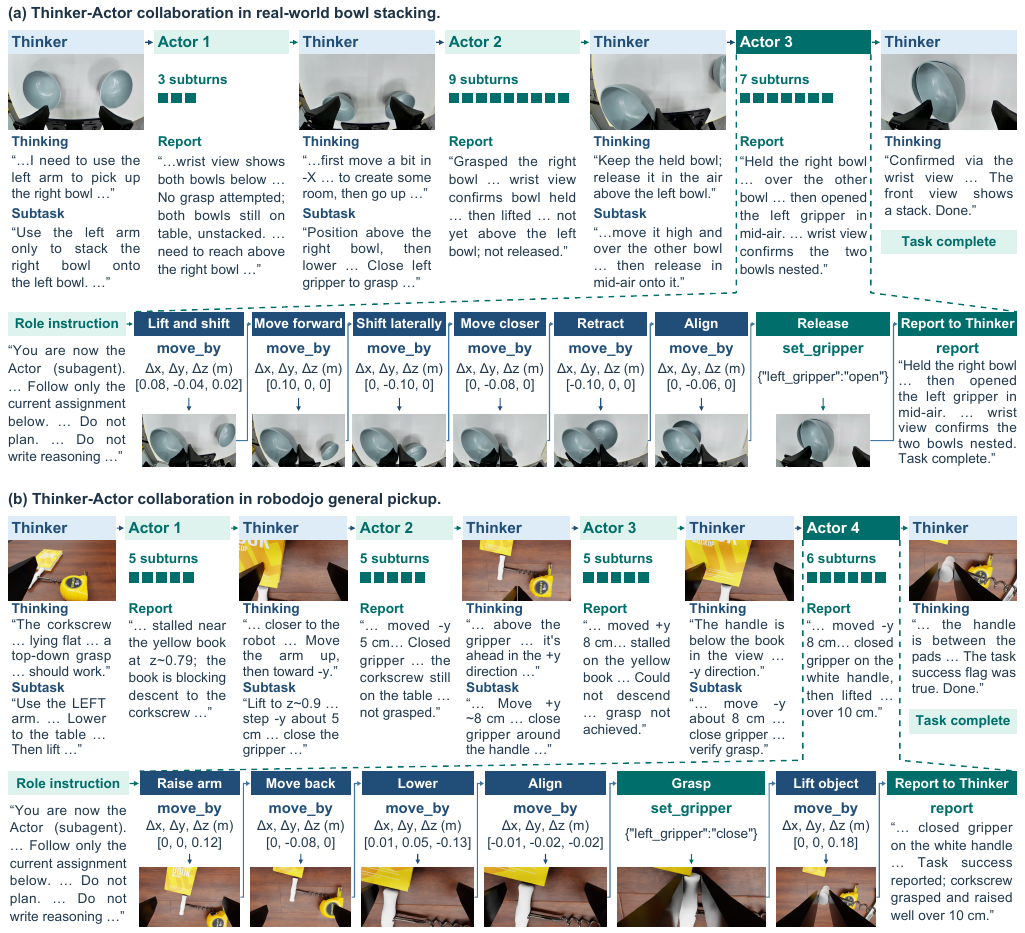}
    
    \caption{\textbf{Thinker--Actor collaboration.} \textit{(a):} Real-world bowl stacking with Piper arms. \textit{(b):} General Pickup in the RoboDojo simulator. In each example, the upper panel illustrates the overall Thinker--Actor interaction, while the lower panel details the final Actor's execution, including tool calls, visual observations, and the final report.}
\label{fig: demo}
\end{figure}

To examine how \modelname{} operates across simulated and physical environments, we trace simulated dual-arm task from RoboDojo and real-world pick-up episode on a single-arm Piper robot in Figure~\ref{fig: demo}. In both settings, the Thinker intervenes on demand to perform high-level spatial reasoning, decompose the task into concrete subtasks, and update the plan as the scene evolves, such as resolving camera viewpoints or adjusting transfer directions. Upon each delegation, the Actor runs directly in non-thinking mode, interleaving low-level \texttt{move\_by} and \texttt{gripper} commands with fresh visual observations before returning a concise \texttt{report} summarizing the outcome and latest state to the Thinker. Across both simulated and real-world executions, precision contact and alignment phases naturally invoke longer closed-loop action sequences than straightforward approach or transport phases, illustrating how \modelname{} dynamically adapts execution length and reasoning frequency to subtask complexity.

\section{Related Works}
\label{sec:related_work}

\subsection{Robot-Use Agents}

GPT-6 Astra has demonstrated the potential of general-purpose vision-language models (VLMs) for zero-shot robot control~\cite{zhang2026unexpected,galbot2026astra}. In this robot-use agent (RUA) paradigm~\cite{isola2026rua,chu2026openrua}, a VLM operates the robot as a tool, issuing commands and observing their effects over multiple turns. Through explicit reasoning, the model can draw on its pretrained knowledge and visual feedback to adapt its plans to new goals and physical constraints, potentially supporting generalization across tasks and embodiments.

\noindent\textbf{Post-training open-weight models.}
One line of work teaches open-weight VLMs to control robots through supervised fine-tuning on agentic rollouts from teacher models~\cite{liu2026guava,zhang2026eta0,zhang2026lento} or scripted policies~\cite{zhang2026datum}. The resulting agents can further improve by learning from their own recovery trajectories~\cite{li2026aurorua} or through online reinforcement learning (RL)~\cite{guo2026fastrua,si2026pyruacoder,zhang2026turborua}. Another line of work applies RL directly in simulation without expert demonstrations, using task success~\cite{pear,liu2026phycoder,qiu2026prime} or verifiable task progress~\cite{li2026neso,xu2026ruar1} as supervision. While reasoning throughout an episode can help agents monitor progress and recover from errors, generating a reasoning trace before every action introduces latency into the control loop.

\noindent\textbf{Efficient reasoning and execution.}
To reduce this latency, recent work trains agents on concise explanations and annotated code~\cite{guo2026fastrua,si2026pyruacoder} or penalizes reasoning tokens beyond a per-turn allowance~\cite{chen2026peargo}. Agents can also act without generating an explicit reasoning trace, as in SPAR's Fast mode~\cite{zhang2026spar} and Lento~\cite{zhang2026lento}. Speculative decoding and specialized GPU kernels further reduce the time per token~\cite{yang2026flashrobo}. Grouping motion primitives into a single call can reduce idle time between actions~\cite{xu2026chunkact,yao2026flashrua}. When inference overlaps with robot motion~\cite{qian2026specrua,zhang2026asyncrua}, the planner can learn whether to schedule the next skill immediately or wait for fresh observations~\cite{zhang2026rart}.

\noindent\textbf{Hierarchical and adaptive control.}
A robot may need fresh observations more often than it needs a new plan. Hierarchical agents delegate execution to a visuomotor policy~\cite{shi2025hirobot} or a local agent~\cite{zhang2026kard}. RobotUse~\cite{lee2026robotuse} uses the same model for planning and execution, with separate interaction histories for the two roles. Other approaches invoke reasoning selectively at the start of an action chunk~\cite{zhan2026unifiedrua}, when local execution checks fail~\cite{xiu2026lazyrua}, or when observations diverge from predictions~\cite{zhou2026apexio}. Native-RUA~\cite{wang2026nativerua} similarly delegates subgoals to an executable program, returning control to the model upon completion or a motion anomaly. In Neso-Flash, deliberate reasoning is decoupled from fast, closed-loop execution, allowing the Thinker to guide multiple actions as the Actor responds to visual feedback.




\section{Limitations and Future Horizons}
\label{sec:limitations}

While \modelname{} substantially accelerates robot-use agents and improves out-of-distribution generalization, several limitations point to directions for future work.

\smallskip
\noindent\textbf{From turn-based decoupling to full-duplex streaming.}
\modelname{} reduces latency by compressing reasoning frequency, yet planning, action generation, and robot execution still proceed sequentially in a half-duplex loop where physical motion waits for reasoning.
A natural next step is a full-duplex streaming architecture that unifies thinking, action generation, and low-level control through continuous prefill and an interleaved context.
Specifically, streaming visual and proprioceptive observations can be incrementally prefilled into kv cache during robot motion, while thinking tokens and new instructions are interleaved within a shared context stream.

\smallskip
\noindent\textbf{Active interruption and adaptive delegation.}
Transitions between thinking and non-thinking execution currently occur only at delegation boundaries: the Actor runs until subtask completion or termination before returning a report and final observation, while the Thinker stays inactive during execution. This rigid handoff can introduce extra corrective steps on successful episodes and omits intermediate observations needed to diagnose subtle execution failures. Supporting active interruption, where the Actor can dynamically escalate to thinking mode upon encountering high uncertainty and the Thinker can preempt an ongoing rollout when visual feedback diverges from the plan, is a promising direction for more responsive and step-efficient control.

\smallskip
\noindent\textbf{Limited scaling validation.}
Constrained by compute, our reinforcement learning experiments train a single model scale on a limited task distribution, leaving large-scale scaling across model sizes, task diversity, and robot embodiments unexplored.
Extending training to larger backbones, broader simulated environments, and real-world embodiments remains an important direction for future work.
\section{Conclusion}
\label{sec:conclusion}

Reasoning and acting in robot manipulation naturally operate at different timescales. A single planning decision can guide multiple actions, each informed by fresh visual feedback. Building on this observation, \modelname{} decouples deliberate reasoning from fast, closed-loop execution within a single multimodal policy. By inheriting the Thinker's reasoning and multimodal context, the Actor can execute a subtask without generating a new reasoning trace at each step. Hierarchical reinforcement learning allows both roles to learn from the same physical interaction, with credit assigned at the level of subtasks and individual actions. On LIBERO, \modelname{} achieves $4.17\times$ the action throughput of Neso-27B while generating 79.1\% fewer tokens per action. \modelname{} also demonstrates improved generalization to unseen tasks and challenging scene variations. These findings suggest that the ability to allocate reasoning according to the demand of manipulation may be fundamental to building efficient and generalizable robot agents.

\bibliographystyle{colm2026_conference}
\bibliography{references}

@article{zhou2026largemultimodalmodels,
  author         = {Zhou, Youwei and Hou, Bohan and Fu, Yankai and Lyu, Yaoxu and Ye, Yifan and Shan, Shilin and
                      Guo, Chen and Liu, Jiaming and He, Ran and Shan, Caifeng and Zhang, Shanghang and
                      Yang, Jianfei and Lu, Zhihe},
  title          = {Large Multimodal Models for Direct Robot Control: {GPT-6} as a Beginning},
  journal        = {arXiv preprint arXiv:2610.28259},
  year           = {2026},
  eprint         = {2610.28259},
  archivePrefix  = {arXiv},
  url            = {https://arxiv.org/abs/2610.28259}
}

@article{deepseekmath,
  title={Deepseekmath: Pushing the limits of mathematical reasoning in open language models},
  author={Shao, Zhihong and Wang, Peiyi and Zhu, Qihao and Xu, Runxin and Song, Junxiao and Bi, Xiao and Zhang, Haowei and Zhang, Mingchuan and Li, YK and Wu, Yang and others},
  journal={arXiv preprint arXiv:2402.03300},
  year={2024}
}

@article{procredit,
  title={ProCredit: From Outcome Rewards to Progress Credit in Agentic Reinforcement Learning},
  author={Ma, Ming and Zhu, Yi and Zhong, Yiran and Zhu, Feida and Liu, Chonghan and Jiao, Pengkun and Wang, Qichao and Jia, Yanhao and Yang, Tianming and Hoi, Steven},
  journal={arXiv preprint arXiv:2609.27532},
  year={2026}
}

@misc{libero,
  author        = {Bo Liu and others},
  title         = {{LIBERO: Benchmarking Knowledge Transfer for Lifelong Robot Learning}},
  year          = {2023},
  eprint        = {2306.03310},
  archivePrefix = {arXiv},
  url           = {https://arxiv.org/abs/2306.03310},
}

@misc{robodojo,
  author        = {Tianxing Chen and others},
  title         = {{RoboDojo: A Unified Sim-and-Real Benchmark for Comprehensive Evaluation of Generalist Robot Manipulation Policies}},
  year          = {2026},
  eprint        = {2607.04434},
  archivePrefix = {arXiv},
  url           = {https://arxiv.org/abs/2607.04434},
}

@misc{pear,
  author        = {Jiaming Tang and Zhuoyang Zhang and Junxian Guo and Fangzhou Zhao and Yilong Zhao and Zekai Li and Xingyang Li and Yuyang Zhao and Song Bian and Zhijian Liu and Song Han},
  title         = {{Training Reasoning Models in Simulation to Natively Use Real Robots}},
  year          = {2026},
  eprint        = {2611.18562},
  archivePrefix = {arXiv},
  primaryClass  = {cs.RO},
  url           = {https://arxiv.org/abs/2611.18562},
}

@misc{physicalintelligence2025pi05,
  title = {{$\pi_{0.5}$: a Vision-Language-Action Model with Open-World Generalization}},
  author = {{Physical Intelligence} and Black, Kevin and Brown, Noah and Darpinian, James and Dhabalia, Karan and Driess, Danny and Esmail, Adnan and Equi, Michael and Finn, Chelsea and Fusai, Niccolo and Galliker, Manuel Y. and Ghosh, Dibya and Groom, Lachy and Hausman, Karol and Ichter, Brian and Jakubczak, Szymon and Jones, Tim and Ke, Liyiming and LeBlanc, Devin and Levine, Sergey and Li-Bell, Adrian and Mothukuri, Mohith and Nair, Suraj and Pertsch, Karl and Ren, Allen Z. and Shi, Lucy Xiaoyang and Smith, Laura and Springenberg, Jost Tobias and Stachowicz, Kyle and Tanner, James and Vuong, Quan and Walke, Homer and Walling, Anna and Wang, Haohuan and Yu, Lili and Zhilinsky, Ury},
  year = {2025},
  eprint = {2504.16054},
  archivePrefix = {arXiv},
  url = {https://arxiv.org/abs/2504.16054},
}

@misc{zhou2025liberopro,
  title = {{LIBERO-PRO: Towards Robust and Fair Evaluation of Vision-Language-Action Models Beyond Memorization}},
  author = {Zhou, Xueyang and Xu, Yangming and Tie, Guiyao and Chen, Yongchao and Zhang, Guowen and Chu, Duanfeng and Zhou, Pan and Sun, Lichao},
  year = {2025},
  eprint = {2510.03827},
  archivePrefix = {arXiv},
  url = {https://arxiv.org/abs/2510.03827},
}

@inproceedings{fei2026liberoplus,
  title = {{LIBERO-Plus}: A Progressive Robustness Benchmark for Visual-Language-Action Models},
  author = {Fei, Senyu and Wang, Siyin and Shi, Junhao and Dai, Zihao and Cai, Jikun and Qian, Pengfang and Ji, Li and He, Xinzhe and Zhang, Shiduo and Fei, Zhaoye and Fu, Jinlan and Gong, Jingjing and Qiu, Xipeng},
  booktitle = {Proceedings of the IEEE/CVF Conference on Computer Vision and Pattern Recognition},
  year = {2026},
  month = jun,
  pages = {38574--38583},
  url = {https://openaccess.thecvf.com/content/CVPR2026/html/Fei_LIBERO-Plus_A_Progressive_Robustness_Benchmark_for_Visual-Language-Action_Models_CVPR_2026_paper.html}
}

@misc{li2026neso,
  title = {{Neso: Unlocking Robot-Use Capability in LLMs Efficiently via Reinforcement Learning}},
  author = {Kehan Li and Kun Xiang and Zesen Cheng and Pengchong Qiao and Minghao Zhu and Bohan Hou and Xin Li and Minghua Zeng and Siteng Huang and Yaxi Zhao and Xu Wang and Siheng Li and Chengju Liu and Jianfei Yang and Deli Zhao and Mingxiu Chen},
  year = {2026},
  eprint = {2612.02557},
  archivePrefix = {arXiv},
  url = {https://arxiv.org/abs/2612.02557},
}

@misc{guo2026fastrua,
  title = {{Fast-RUA: Post-Training a Real-Time Robot-Use Agent}},
  author = {Yanjiang Guo and Haodong Yan and Zhide Zhong and Tun Ban and Jingyue Gao and Xiang Ji and Chenxin Liu and Yichen Liu and Qingzhou Lu and Yibo Ma and Chengming Shi and Qingyuan Yang and Puzhen Yuan and Shunkai Zhou and Xiang Zhu and Haoang Li and Jianyu Chen},
  year = {2026},
  eprint = {2612.06021},
  archivePrefix = {arXiv},
  url = {https://arxiv.org/abs/2612.06021},
}

@misc{shi2025hirobot,
  title = {{Hi Robot: Open-Ended Instruction Following with Hierarchical Vision-Language-Action Models}},
  author = {Lucy Xiaoyang Shi and Brian Ichter and Michael Equi and Liyiming Ke and Karl Pertsch and Quan Vuong and James Tanner and Anna Walling and Haohuan Wang and Niccolo Fusai and Adrian Li-Bell and Danny Driess and Lachy Groom and Sergey Levine and Chelsea Finn},
  year = {2025},
  eprint = {2502.19417},
  archivePrefix = {arXiv},
  url = {https://arxiv.org/abs/2502.19417},
}

@misc{unirobotagent,
  title = {{Democratizing Robot-Use Agents: A Unified Harness with Open Models}},
  author = {Yuan, Jiarui and Zuo, Yuxin and Huang, Xiaoyu and Zhang, Wenbo and Park, Kwanyoung and Yang, Junlin and Zhang, Tianxiang and Chen, Ruoqu and Ouyang, Yutao and He, Bingxiang and Lv, Xingtai and Wu, Hongjin and Liu, Jiajun and Zhao, Jiahao and Luo, Tianwei and Li, Haozhan and Qian, Cheng and Ge, Jiaxin and Gao, Huan-ang and Yang, Kaisen and Deng, Jiaqi and Xu, Qixin and Huang, Siqiao and Zhou, Bowen and Xu, Mengdi and Liu, Zhiyuan and Abbeel, Pieter and Ding, Ning},
  year = {2026},
  eprint = {2611.01560},
  archivePrefix = {arXiv},
  url = {https://arxiv.org/abs/2611.01560},
}

@misc{zhang2026unexpected,
  title = {{An Unexpected Robot Policy: Early Evaluations of GPT-6 Astra on RoboDojo and Beyond}},
  author = {Zhang, Wenbo and Wang, Kaixuan and Ouyang, Yutao and Huang, Xiaoyu and Li, Liyang and Su, Kailun and Jin, Weiyang and Chai, Wenhao and Liang, Haotian and Dou, Zhiyang and Chen, Yue and Chen, Tianxing},
  year = {2026},
  eprint = {2609.24170},
  archivePrefix = {arXiv},
  url = {https://arxiv.org/abs/2609.24170},
}

@article{yuan2026fast,
  title={Fast-wam: Do world action models need test-time future imagination?},
  author={Yuan, Tianyuan and Dong, Zibin and Liu, Yicheng and Zhao, Hang},
  journal={arXiv preprint arXiv:2603.16666},
  year={2026}
}

@misc{qwen38,
    title = {Qwen3.8-Max: A New Bar for Coding and Cowork},
    url = {https://qwen.ai/blog?id=qwen3.8},
    author = {{Qwen Team}},
    month = {August},
    year = {2026}
}

@misc{qwen35blog,
    title = {Qwen3.5: Towards Native Multimodal Agents},
    url = {https://qwen.ai/blog?id=qwen3.5},
    author = {Qwen Team},
    month = {February},
    year = {2026}
}

@article{xu2026deepseek,
  title={Deepseek-v4. 1-flash: Pushing the limits of kv cache compression},
  author={Xu, Anyi and Li, B and Lin, Bangcai and Xue, Bing and Xian, BingCheng and Xu, Bingzheng and Wu, Bochao and Zhang, Bowei and Deng, Boyi and Yu, CC and others},
  journal={arXiv preprint arXiv:2609.19969},
  year={2026}
}

@misc{openai2026gpt6astra,
  title        = {{GPT-6 Astra}: A New Generation of Intelligence},
  author       = {{OpenAI}},
  year         = {2026},
  month        = {sep},
  url          = {https://openai.com/index/gpt-6-astra/},
  note         = {Model release and technical overview}
}

@inproceedings{yao2025tis,
  title     = {On the Rollout-Training Mismatch in Modern {RL} Systems},
  author    = {Yao, Feng and Liu, Liyuan and Zhang, Dinghuai
               and Dong, Chengyu and Shang, Jingbo and Gao, Jianfeng},
  booktitle = {17th Annual Workshop on Optimization for Machine Learning},
  year      = {2025},
  url       = {https://www.opt-ml.org/papers/2025/paper116.pdf}
}

@misc{marek2026scorecentering,
  title         = {Score Centering Stabilizes Off-policy Reinforcement Learning},
  author        = {Marek, Martin and Ryabinin, Max},
  year          = {2026},
  eprint        = {2609.20807},
  archivePrefix = {arXiv},
  primaryClass  = {cs.LG},
  url           = {https://arxiv.org/abs/2609.20807}
}

@misc{anthropic2024computeruse,
  author = {{Anthropic}},
  title = {{Developing a computer use model}},
  year = {2024},
  month = oct,
  howpublished = {\url{https://www.anthropic.com/news/developing-computer-use}}
}

@misc{openai2025cua,
  author = {{OpenAI}},
  title = {{Computer-Using Agent}},
  year = {2025},
  month = jan,
  howpublished = {\url{https://openai.com/index/computer-using-agent/}}
}

@article{zhang2026eta0,
  title = {{$\eta_0$: On the Emergence of Robot Use Capabilities in Agentic Models}},
  author = {Yifei Zhang and Zezheng Huai and Jinhao Wu and Yitong Chen and Yubang Wang and Yang Wang and Changyi Li and Yuhao Xu and Haocheng Xu and Jiahao Lu and Shicheng Fang and Sixian Li and Haozhe Zhang and Xuyang Ge and Lei Xiao and Pengfang Qian and Qiming Fan and Yikang Zhou and Jingjing Gong and Yang Gao and Jing Huo and Jie Tang and Hechang Chen and Yuxin Wang and Kai Lv and Xipeng Qiu},
  journal = {arXiv preprint arXiv:2612.40976},
  year = {2026},
  url = {https://arxiv.org/abs/2612.40976}
}

@article{si2026pyruacoder,
  title = {{PyRUA-Coder 1.0: Towards a Real-Time Open-World Robot-Use Agent}},
  author = {Ruiyang Si and Guodong Lv and Jiayu Huang and Haoqing Wang and Xiaoyi Zhang and Kewei Zhang and Feixiang Ruan and Yintianrun Zhang and Yufan Deng and Yichen Liu and Xu Huang and Ye Huang and Yihao Zhang and Hao Chen and Shukai Gong and Duomin Wang and Haiwen Feng and Xiuyu Li and Zhen Dong and Daquan Zhou},
  journal = {arXiv preprint arXiv:2612.17172},
  year = {2026},
  url = {https://arxiv.org/abs/2612.17172}
}

@article{yang2026flashrobo,
  title = {{FlashRobo: Your VLM is a Robot Policy via Real-Time Reasoning}},
  author = {Xiyuan Yang and Lingjie Chen and Pinxin Liu and Shentao Yang and Tianxin Wei and Chenyue Li and Xuying Ning and Yuejia Li and Jing Lyu and Jianshu Zhang and Bingxuan Li and Rui Pan and Hanghang Tong and Jingrui He and Zhenyu Liao},
  journal = {arXiv preprint arXiv:2612.36461},
  year = {2026},
  url = {https://arxiv.org/abs/2612.36461}
}

@article{qian2026specrua,
  title = {{SpecRUA: Speculative Robot-Use Agents}},
  author = {Yu-Yang Qian and Xinghao Xie and Yuanbo Yang and Lanxiang Hu and Shaoxiong Duan and Hao Zhang and Peng Zhao},
  journal = {arXiv preprint arXiv:2612.14929},
  year = {2026},
  url = {https://arxiv.org/abs/2612.14929}
}

@article{zhang2026spar,
  title = {{Scaling Native Robot Use in Foundation Models from Pre-Training to Real-Time Deployment}},
  author = {Manyuan Zhang and Pingrui Zhang and Jinjia Lin and Guanglu Wan and Jie Hu},
  journal = {arXiv preprint arXiv:2612.22941},
  year = {2026},
  url = {https://arxiv.org/abs/2612.22941}
}

@article{liu2026phycoder,
  title={Phycoder: Physical Coding Model via Efficient Reinforcement Learning for Generalizable and Native Robot-Use},
  author={Liu, Xvyuan and Zhang, Honglin and Zheng, Zhiheng and Wang, Zhaolu and Li, Zhuohang and Xu, Jingbo and Du, Yuwei and Fang, Jianjie and Zhang, Xin and Tang, Rongze and others},
  journal={arXiv preprint arXiv:2612.15470},
  year={2026}
}

@article{galbot2026astra,
  title = {{Systematically Exploring the Capabilities of GPT-6 Astra as Embodied Policies}},
  author = {{Galbot Team} and Xuchuan Chen and Xiaoqian Cheng and Yu Deng and Lihe Ding and Shaocong Dong and Xiangjun Gao and Haozhe Jia and Zekai Li and Zhoujian Li and Yunrui Lian and Sikai Liang and Chenghuai Lin and Dairu Liu and Jiahang Liu and Qingtao Liu and Yuxuan Ma and Zekun Qi and Jiayi Su and He Wang and Ruochen Xu and Tianyu Xu and Xudong Xu and Zhe Xu and Mi Yan and Siming Yan and Li Yi and Ruixi Yu and Jinlu Zhang and Yintianrun Zhang and Zhikai Zhang and Zhizheng Zhang and Yixin Zheng and Weiyi Zhu},
  journal = {arXiv preprint arXiv:2609.38537},
  year = {2026},
  url = {https://arxiv.org/abs/2609.38537}
}

@misc{isola2026rua,
  author = {Phillip Isola},
  title = {{Robot-Use Agents}},
  year = {2026},
  month = sep,
  howpublished = {\url{https://web.mit.edu/phillipi/www/writing/robot-use-agents.html}}
}

@article{chu2026openrua,
  title = {{OpenRUA: Robot-Use Agents Are Zero-Shot Visuomotor Policies}},
  author = {Zhaoyang Chu and Earl T. Barr and Claire Le Goues and Peter O'Hearn and Mark Harman and Federica Sarro and He Ye},
  journal = {arXiv preprint arXiv:2610.02459},
  year = {2026},
  url = {https://arxiv.org/abs/2610.02459}
}

@article{zhang2026datum,
  title = {{Datum: A Simple yet Surprisingly Strong Baseline for Native Robot-Use Agents}},
  author = {Chubin Zhang and Zhibin Wang and He Zhu and Xingrui Yu and Yikai Zhao and Yuhan Chen and Bo An and Lingkai Kong},
  journal = {arXiv preprint arXiv:2612.35146},
  year = {2026},
  url = {https://arxiv.org/abs/2612.35146}
}

@article{li2026aurorua,
  title = {{AuroRUA: Training VLMs into Open-Source Robot-Use Agents with Reflective Fine-Tuning}},
  author = {Rui Li and Zexin He and Chengkai Jin and Zhi Hou and Xingang Pan},
  journal = {arXiv preprint arXiv:2612.31345},
  year = {2026},
  url = {https://arxiv.org/abs/2612.31345}
}

@article{zhang2026turborua,
  title = {{Think Faster, Act Better: Scaling Down Tool-Free Robot-Use Agents}},
  author = {Dengming Zhang and Jun-Tao Tang and Kengyi Wang and Xiru Hu and Chenyu Wang and Minghao Liu and Enrong Xie and Yilin Yang and Mingda Chen},
  journal = {arXiv preprint arXiv:2612.21840},
  year = {2026},
  url = {https://arxiv.org/abs/2612.21840}
}

@article{qiu2026prime,
  title = {{Scaling Robotic Problem Solving Agents through RL in Programmable Physical Worlds}},
  author = {Xiaowen Qiu and Qinhong Zhou and Diyi Hu and Keyue Jiang and Zeyuan Yang and Yuncong Yang and Jiaben Chen and Hongxin Zhang and Chunru Lin and Aneesh Sathe and Yian Wang and Sunli Chen and David Held and Jiajun Wu and Thomas L. Griffiths and Yejin Choi and Wojciech Matusik and Joshua B. Tenenbaum and Hanqing Zeng and Chuang Gan},
  journal = {arXiv preprint arXiv:2612.33800},
  year = {2026},
  url = {https://arxiv.org/abs/2612.33800}
}

@article{xu2026ruar1,
  title = {{RUA-R1: Scaling Reinforcement Learning across Heterogeneous Simulators for Robot-Use Agents}},
  author = {Zhexuan Xu and Yuchen Yan and Zuojun Li and Ke Cheng and Changwei Peng and Hao Lin and Chunyang Zhu and Zhen Guo and Zhanpeng Huang and Ranwen Jia and Caizimu Shen and Jialin Zhang and Xu Fu and Lei Ke and Zhijun Chen and Yanghao Li and Wenhao Tang and Wenbo Li and Yinuo Chen and Qi Yao and Ke Yang and Weiyang Wang and Shengbang Liu and Yufan Chen and Haoyang Yu and Tianlin Li and Quanlu Zhang and Boxun Li and Feng Gao and Chao Yu and Yu Wang},
  journal = {arXiv preprint arXiv:2612.41437},
  year = {2026},
  url = {https://arxiv.org/abs/2612.41437}
}

@article{chen2026peargo,
  title = {{PEAR-Go: Learning to Use Robots Efficiently}},
  author = {Zigeng Chen and Zhenxiong Tan and Ruonan Yu and Xinchao Wang},
  journal = {arXiv preprint arXiv:2612.29072},
  year = {2026},
  url = {https://arxiv.org/abs/2612.29072}
}

@article{zhang2026lento,
  title = {{Lento 1.0: Unlocking Real-time Generalist Robot-Use Agents via Minimal-Complete Interfaces}},
  author = {Yixian Zhang and Yi Nie and Zuojun Li and Huanming Zhang and Jing Wei and Zhipeng Hu and Wenbo Li and Jiakai Zhou and Ke Cheng and Xu Fu and Zhijun Chen and Chunyang Zhu and Xin Xu and Jiaji Rao and Xi Luo and Lei Ke and Wenhao Tang and Qiuyi Gu and Xu Chen and Rui Ao and Kangyu Li and Minhang Huang and Chao Chen and Yuzhuo Miao and Jialin Zhang and Baodong Wu and Quanlu Zhang and Boxun Li and Wenbo Ding and Yu Wang and Feng Gao and Chao Yu},
  journal = {arXiv preprint arXiv:2612.18627},
  year = {2026},
  url = {https://arxiv.org/abs/2612.18627}
}

@article{xu2026chunkact,
  title = {{ChunkAct: Action Chunking for Agentic Robotics}},
  author = {Bingxin Xu and Wenrui Bao and Xinxin Liu and Jiawei Zhou and Yuzhang Shang and Emilio Ferrara},
  journal = {arXiv preprint arXiv:2610.18874},
  year = {2026},
  url = {https://arxiv.org/abs/2610.18874}
}

@article{yao2026flashrua,
  title = {{FlashRUA: Slow-Early, Fast-Late Robot-Use Agents via Amortized Action Queues, Quick Preemption, and Queue-Level RL}},
  author = {Lin Yao},
  journal = {arXiv preprint arXiv:2612.13580},
  year = {2026},
  url = {https://arxiv.org/abs/2612.13580}
}

@article{zhang2026asyncrua,
  title = {{Keep Moving, Robot}},
  author = {Shihua Zhang and Zhenxiong Tan and Shizun Wang and Qiuhong Shen and Xinchao Wang},
  journal = {arXiv preprint arXiv:2612.35234},
  year = {2026},
  url = {https://arxiv.org/abs/2612.35234}
}

@article{zhang2026rart,
  title = {{RA-RT: Robot Agents in Real Time via Learned Asynchronous Skill Scheduling}},
  author = {Chi Zhang and Shumin Meng and Yingge Xie and Xiao Long and Zhaoxi Chen and Wanpeng Zhang and Sipeng Zheng and Zongqing Lu},
  journal = {arXiv preprint arXiv:2611.40946},
  year = {2026},
  url = {https://arxiv.org/abs/2611.40946}
}

@article{zhang2026kard,
  title = {{KARD: A Systematic Design of Robot-Use Agents for Complex Bimanual Manipulation Tasks}},
  author = {Chunyang Zhang and Chenxu Wang and Yehang Zhang and Haojian Huang and Wenqian Li and Dan Qiao and Zhenqiu Zhou and Ruize Gao and Binghui Xie and Peiran Dong and Yingjie Xu and Leyi Wu and Bohan Zhou and Shiyuan Deng and Haozhi Wang and Han Yang and Chunchun Yang and Yangkai Wei and Tianyi Zhang and Kaiwen Zhou and Zexi Li and Yinchuan Li},
  journal = {arXiv preprint arXiv:2612.01893},
  year = {2026},
  url = {https://arxiv.org/abs/2612.01893}
}

@article{lee2026robotuse,
  title = {{RobotUse: Allocating Computation, Context, and Decisions}},
  author = {Junhoo Lee and Injun Baek and Seungyeon Kim and Suhyun Jeon and Minkyu Kim and Baekseung Kim and Nojun Kwak},
  journal = {arXiv preprint arXiv:2610.04929},
  year = {2026},
  url = {https://arxiv.org/abs/2610.04929}
}

@article{zhan2026unifiedrua,
  title = {{Unified-RUA: Unifying Multimodal Reasoning and Continuous Trajectory Generation in a Robot-Use Agent}},
  author = {Dijia Zhan and Zhuo Li and Songhua Yang and Xuemiao Xu and Jie Tang},
  journal = {arXiv preprint arXiv:2612.16356},
  year = {2026},
  url = {https://arxiv.org/abs/2612.16356}
}

@article{xiu2026lazyrua,
  title = {{LazyRUA: Why Plan Again When You Can Act?}},
  author = {Waikit Xiu and Zhiwei Chen and Boyuan Zheng and Jiye Liu and Yuanhao Bai and Zhongtao Rao and Ziyu Lin and Qiang Lu and Mingyang Zhao and Haoang Li and Xinhu Zheng},
  journal = {arXiv preprint arXiv:2612.42814},
  year = {2026},
  url = {https://arxiv.org/abs/2612.42814}
}

@article{zhou2026apexio,
  title = {{Hy-Embodied-Apexio-1.0: Always-On Perceptual Embodied X-agent for Interactive Operations}},
  author = {Weijie Zhou and Yuyang Zhang and Zibo Zhang and Chengwei Zhu and Yufei Huang and Zeyu Huang and Yuchun Guo and Haitao Lin and Minghui Wang and Yubo Dong and Kaixuan Wang and Xingyu Zhou and Mingming Yu and Lingzhu Xiang and Ling Chen and Yajuan Zhu and Yueyu Long and Yuchen Si and Zisheng Lu and He Zhang and Zhengyou Zhang},
  journal = {arXiv preprint arXiv:2612.13810},
  year = {2026},
  url = {https://arxiv.org/abs/2612.13810}
}

@article{wang2026nativerua,
  title = {{Native-RUA: Learning to Use Robots Beyond Action Policies}},
  author = {Zidong Wang and Bolun Wang and Zile Wang and Runjia Qian and Guanjie Chen and Fan Xie and Xiaoyang Tang and Yaokun Li and Yuhan Zhou and Xingyu Lai and Zeyu Lu and Xiangyuan Xue and Fan Wu and Yunyi Li and Zexiang Liu and Fei Kang and Mengyin An and Yaohui Wang and Wanli Ouyang and Yang Liu and Yangguang Li},
  journal = {arXiv preprint arXiv:2612.28879},
  year = {2026},
  url = {https://arxiv.org/abs/2612.28879}
}

@misc{ora2026v01,
  title        = {{ORA} v0.1: Robot-Use Agents Now Write Code, Move Smoothly, and Reach 40\% on {RoboDojo}},
  author       = {Yuanbo Yang and Junda Chen and Quanquan Peng and Yulun Wu and Shaoxiong Duan and Hao Zhang},
  year         = {2026},
  month        = nov,
  howpublished = {FastRUA Blog},
  url          = {https://fastrua.ai/blog/2026-11-code-mode/}
}

@article{hu2026roma,
  title={RoMA: VLM as universal robot policy via environment scaling},
  author={Hu, Siyuan and Diao, Haiwen and Hu, Kairui and Fan, Weichen and Liu, Ziwei},
  journal={arXiv preprint arXiv:2611.41797},
  year={2026}
}

@inproceedings{liu2026guava,
  title={Guava: Distilling frontier VLMs into a compact agent through a robotic manipulation harness},
  author={Liu, Haowen and Li, Xirui and Yao, Shaoxiong and Shi, Peng and Zhou, Tianyi and Huang, Jia-Bin and Huang, Furong and Mao, Jiayuan},
  booktitle={4th CoRL Workshop on Learning Effective Abstractions for Planning (LEAP)},
  year={2026}
}

\clearpage
\appendix
\section*{Appendix}\addcontentsline{toc}{section}{Appendix}

\section{Contributors}
\label{app:contributors}

\noindent\textbf{Core contributors:} 
Pengchong Qiao, Kehan Li, Zesen Cheng, Minghao Zhu, Kun Xiang, Bohan Hou, Xin Li.\\
\textbf{Contributors:} Siteng~Huang, Minghua~Zeng, Min Fu, Yaxi~Zhao, Siheng~Li.\\
\textbf{Senior advisory:} Chengju~Liu, Jianfei~Yang, Deli~Zhao, Mingxiu~Chen.

\end{document}